\documentclass[11pt]{article}

\usepackage{xurl}
\usepackage{hyperref}
\usepackage[]{acl}
\usepackage{times}
\usepackage{latexsym}
\usepackage[T1]{fontenc}
\usepackage[utf8]{inputenc}
\usepackage{microtype}
\usepackage{inconsolata}
\usepackage{graphicx}
\usepackage{booktabs}
\usepackage{multirow}
\usepackage{array}
\usepackage{makecell}
\usepackage{amsmath}
\usepackage{amssymb}
\usepackage{tikz}
\usetikzlibrary{arrows.meta}
\usepackage{float}
\usepackage[algo2e,ruled,vlined,linesnumbered]{algorithm2e}

\newcommand{\method}{\textnormal{BoRSI}}
\newcommand{\papertablestyle}{%
  \footnotesize
  \setlength{\tabcolsep}{2pt}%
  \setlength{\heavyrulewidth}{1pt}%
  \setlength{\lightrulewidth}{0.4pt}%
  \setlength{\cmidrulewidth}{0.35pt}%
  \setlength{\aboverulesep}{1.5pt}%
  \setlength{\belowrulesep}{1.5pt}%
  \renewcommand{\arraystretch}{1.16}%
}
\newcommand{\tablehead}[1]{\makecell[c]{\bfseries #1}}
\definecolor{tbdink}{HTML}{791E38}

\title{\method: Brain-Oriented Recursive Self-Improvement for Agents}
\author{
  \textbf{Yanjing Yang$^{1}$,
  Lyuye Zhang$^{2}$,
  Shi Yan$^{1}$,
  Wenbo Guo$^{3}$}, 
  Bohan Liu$^{1}$,
  Chenxing Zhong$^{4}$, \\
  \textbf{Yang Liu$^{3}$,
  He Zhang$^{1}$} \\[4pt]
  $^{1}$Nanjing University
  \quad $^{2}$Nankai University \\
  $^{3}$Nanyang Technological University \\
  $^{4}$Nanjing University of Science and Technology
}
\begin{document}
\maketitle

\begin{abstract}
Self-improvement enables general-purpose agents to accumulate capabilities and adapt to new tasks. Yet task-specific learning can overfit feedback and interfere with prior knowledge, limiting memory generalization. To address this problem, we design \method{} (\underline{B}rain-\underline{o}riented \underline{R}ecursive \underline{S}elf-\underline{I}mprovement), a cognitive agent motivated by complementary learning systems and sleep-related memory consolidation. Rapid hippocampal encoding and integration into cortical knowledge motivate preserving individual evidence while consolidating shared relations. \method{} organizes this process through episodic, long-term, and working memory. Within long-term memory, Abstraction links diagnosed episodes into generalizable experience anchors with explicit roles, relations, and applicability boundaries. Reverse Grounding binds these roles to current entities and reconstructs task-specific Chain-of-Thought Action. Independent verification updates the evidence supporting or restricting subsequent reuse. This architecture couples experience consolidation with action reconstruction throughout self-improvement. \method{} achieves leading performance across three standard benchmarks and one long-horizon software-engineering benchmark, resolving 83.93\% of held-out DeepSWE tasks and completing 94.64\% of AppWorld computer-use tasks. The results support experience reuse through this brain-inspired organization of agent memory.
\end{abstract}

\section{Introduction}
\label{sec:introduction}

Self-improvement enables general-purpose agents to accumulate capabilities from experience and adapt to unfamiliar tasks. Long-horizon software engineering makes this ability especially important \citep{jimenez2024swe}. The harness must organize learning so that new tasks benefit from earlier experience while prior capabilities remain available.

Recent methods retain textual feedback \citep{shinn2023reflexion}, distill reusable strategies \citep{ouyang2026reasoningbank}, and improve skills or executable harnesses \citep{yang2026skillopt,lin2026agentic,xu2026harness2}. Repeated selection can overfit feedback \citep{dwork2015generalization}, with gains shrinking on held-out tasks \citep{xia2026rrsi}. The design problem extends from extracting useful content to organizing how evidence becomes general knowledge and how that knowledge is applied. Complementary learning systems separate rapid episodic encoding from integration into cortical knowledge \citep{McClelland_1995,Kumaran_2016}. Sleep-related reactivation connects individual experiences with subsequent consolidation \citep{wilson1994reactivation,girardeau2009ripples,rasch2007odorcues}, motivating a memory architecture that coordinates evidence preservation, relational abstraction, and task-specific reuse.

To address memory generalization across tasks, we design \method{}, a brain-inspired cognitive harness with a fixed solver. Episodic Memory~\citep{anthropic2025claudememory} preserves concrete evidence, Long-Term Memory organizes reusable knowledge, and Working Memory supports current execution. Within LTM, a complementary learning organization links specific instances to generalizable \textsc{Experience Anchors}. \textbf{Abstraction} consolidates recurring relations across diagnosed episodes into roles, action patterns, and applicability boundaries. \textbf{Grounding} reverses this direction, binding abstract roles to current entities to construct Chain-of-Thought Action. Verification feeds the outcome back into memory. The resulting improvement cycle specifies how knowledge is formed, instantiated, and revised.

We evaluate \method{} on three standard benchmarks and long-horizon software engineering. It achieves leading reported performance across all four, resolving 83.93\% of held-out DeepSWE tasks and completing 94.64\% of AppWorld tasks (Table~\ref{tab:main}). The frozen DeepSWE snapshot also supports held-out generalization alongside final improvement-set retention (Table~\ref{tab:retention}).

The remaining experiments connect the architecture to its operation. Anchor activations show repeated access to shared relations (Table~\ref{tab:coverage-efficiency}). Paired cross-model evaluation measures the scope and boundaries of frozen knowledge reuse (Table~\ref{tab:transfer}). Module ablations test consolidated anchors against raw episodes and task-conditioned Grounding against full-store injection (Table~\ref{tab:ablation}). These comparisons assess the complete consolidation and access mechanisms.

Our main three contributions are as follows::
\begin{itemize}
    \item \textbf{Brain-inspired memory architecture.} We translate complementary learning and consolidation into linked episodic evidence, long-term anchors, and task-specific Working Memory.
    \item \textbf{Abstraction and reverse Grounding.} We couple cross-episode relational consolidation with role binding to construct and verify task-specific Chain-of-Thought Action.
    \item \textbf{Empirical validation.} We evaluate performance on 3+1 benchmarks and examine retention, anchor reuse, cross-model transfer, and module ablations.
\end{itemize}

\section{Related Work and Motivation}
\label{sec:background}

\subsection{Related Work}
\label{sec:related}

\textbf{Feedback and self-improvement.} ReAct \citep{yao2022react} and Self-Refine \citep{madaan2023selfrefine} refine task execution, while Reflexion \citep{shinn2023reflexion} retains feedback across attempts. STOP \citep{zelikman2024stop}, the Darwin G\"odel Machine \citep{zhang2026darwin}, and Hyperagents \citep{zhang2026hyperagents} revise programs and improvement procedures. We improve a fixed solver's external knowledge, distinguishing task gains from improvements to the learning procedure \citep{surina2026waiting}.

\textbf{Harness and workflow optimization.} Search revises prompts and pipelines \citep{khattab2024dspy,agrawal2025gepa}, workflows \citep{hu2025adas,zhang2025aflow}, harnesses \citep{lee2026metaharness,lin2026agentic,lee2026rhi,xu2026harness2}, and skills \citep{wang2026metaskill,yang2026skillopt}. Update allocation \citep{wu2026coevo}, observation grounding \citep{yang2026groundedrsi}, and verification \citep{yi2026armil,yang2025dlap} guide revision. We consolidate relations connecting observed failures to future interventions.

\textbf{Experience and structured memory.} Retrieval and reflection preserve context \citep{lewis2020retrieval,park2023generative,packer2023memgpt,zhong2024memorybank}. ExpeL \citep{zhao2024expel} extracts cross-task insights and retrieves experiences. ReasoningBank \citep{ouyang2026reasoningbank} distills strategies from successful and failed trajectories. ACE \citep{zhang2026ace} develops reusable context, while RAPTOR \citep{sarthi2024raptor} and MemTree \citep{rezazadeh2025memtree} organize summaries. Our focus is the organization of consolidation and application: an anchor retains a relation with explicit roles, boundaries, and evidence links, and Grounding binds that relation to a new task. Distillation supplies content within this cycle, while the memory architecture governs how that content becomes an applicable intervention.

\textbf{Continual learning and retention.} Constraints and replay address interference \citep{kirkpatrick2017overcoming,lopezpaz2017gem,shin2017continual,rolnick2019experience}. SERAC \citep{mitchell2022serac} retrieves edits, while parameter-efficient updates and context internalization modify model weights \citep{hu2022lora,zhang2026cortex}. We retain external knowledge and evaluate frozen snapshots for both generalization and retention.

\subsection{Motivation and Design Rationale}
\label{sec:motivation}

\begin{figure*}[t]
\centering
\includegraphics[width=\textwidth]{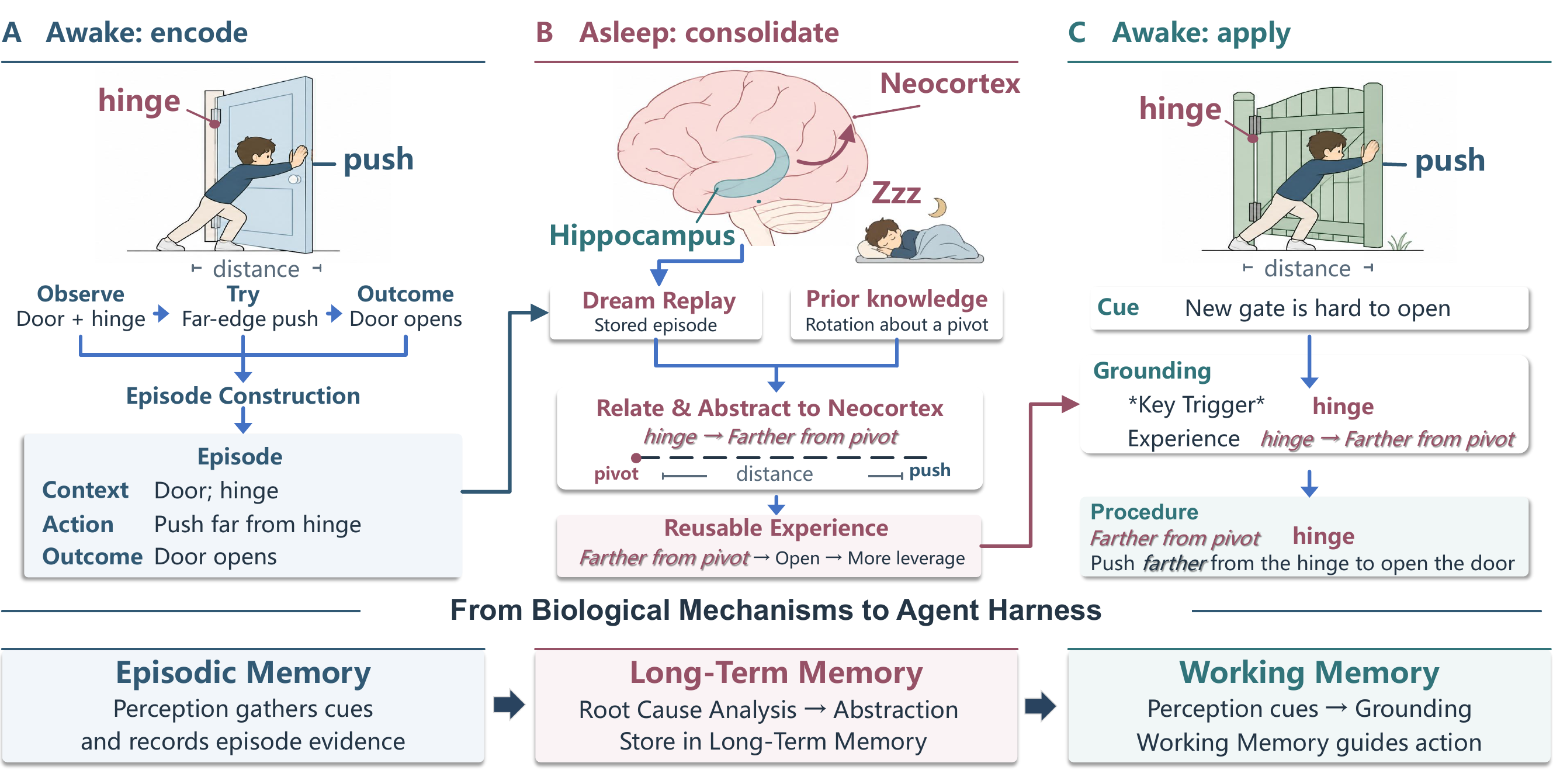}
\caption{From concrete experience to reusable knowledge and task-specific action. A \textit{door} episode (A) yields a leverage relation stored as an experience anchor (B). Grounding binds its roles to a \textit{gate}(C).}
\label{fig:sleep-application}
\end{figure*}

Complementary learning systems distinguish rapid encoding of specific experiences from integration of shared structure \citep{McClelland_1995,Kumaran_2016}. Generalization-optimized consolidation motivates selective memory transfer \citep{sun2023organizing}, and Cortex applies systems consolidation to parametric memory \citep{zhang2026cortex}. These principles motivate preserving episodic evidence alongside reusable anchors in the harness. Sleep-related reactivation motivates consolidation beyond the original execution context \citep{wilson1994reactivation,girardeau2009ripples,wagner2004sleep,rasch2007odorcues}. Accordingly, Abstraction groups diagnosed episodes and integrates recurring relations. Schema learning motivates explicit shared roles and applicability boundaries \citep{ghosh2014memory,dudai2015consolidation,gilboa2017neurobiology,gick1983schema,Tse_2007}. Cued recall and relational mapping motivate Grounding: current cues select relevant knowledge, and role binding reconstructs an action for the present situation \citep{gentner1983structure,horner2015completion,pan2026relational}. These principles determine what the memory modules retain and how knowledge moves between them.

Figure~\ref{fig:sleep-application} illustrates this organization. \emph{Episodic Memory} records a door-pushing episode (A). Abstraction retains the relation that equal perpendicular force produces more torque farther from a pivot when rotation is possible. \emph{Long-Term Memory} stores the pivot and contact-point roles, relation, action pattern, and boundary as an anchor (B). Grounding binds these roles to a new gate and constructs an action in \emph{Working Memory} (C). Verification may reveal a latch and revise applicability. The transferred object is the relation and its conditions, instantiated with the new gate's entities.

\section{\method{} Framework}
\label{sec:method}

\begin{figure*}[t]
\centering
\includegraphics[width=\textwidth]{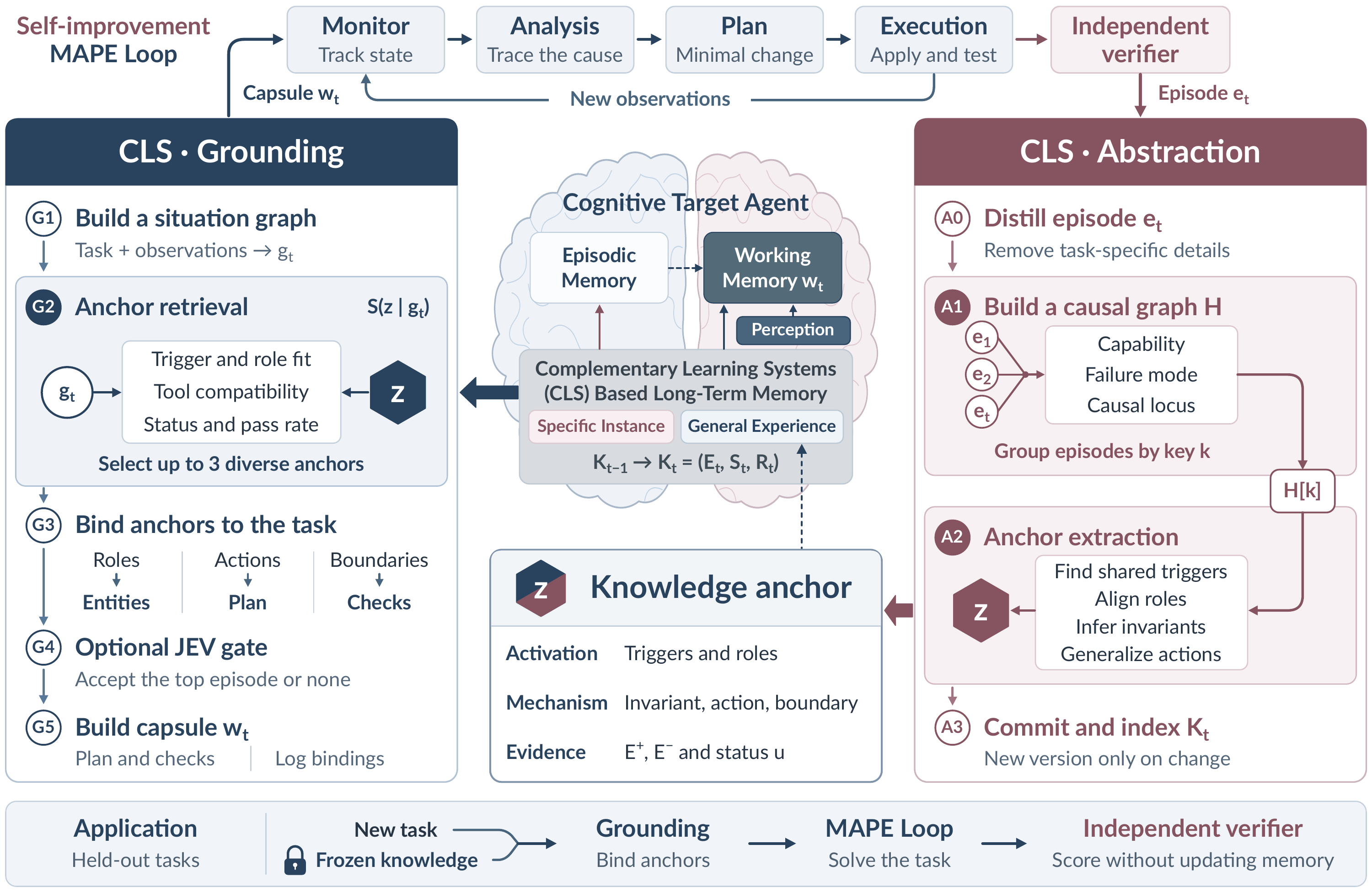}
\caption{Workflow of \method{}.}
\label{fig:overview}
\end{figure*}

\subsection{Brain-inspired Memory Architecture}
\label{sec:formulation}

\method{} organizes experience through three memory modules: Episodic Memory, Long-Term Memory, and Working Memory (Figure~\ref{fig:overview}). Their division separates evidence acquisition, relational consolidation, and task-conditioned execution. Abstraction and Grounding connect these computations through the same anchors.

\textbf{Episodic Memory.} $\mathcal E_t$ retains distilled observations, decisions, diagnoses, and verifier outcomes from individual trials. Task and outcome provenance preserves the concrete evidence needed to interpret a success or failure.

\textbf{Long-Term Memory.} $\mathcal S_t$ implements a complementary learning organization within LTM, inspired by the distinction between specific experiences and integrated knowledge \citep{McClelland_1995,Kumaran_2016}. Instance-level links retain episodic evidence. Abstraction groups recurring relations into role-based anchors, and supporting or contradicting episodes revise their applicability. This organization keeps reusable structure linked to the concrete observations from which it was learned. Prerequisite schemas encode general execution contracts through a separate channel, while domain schemas supply conditionally applicable knowledge.

\textbf{Working Memory.} $W_t$ combines current observations and hypotheses with a task-specific capsule $w_t$. Grounding constructs this capsule from LTM, binding anchor roles to current entities and producing \emph{Chain-of-Thought Action} (CoT Action) $C_t$: diagnostic reasoning, proposed actions, constraints, and checks. Working Memory is instantiated for each task, while verified experience updates the persistent stores.

Persistent knowledge is the immutable snapshot
\begin{equation}
K_t=(\mathcal E_t,\mathcal S_t,\mathcal R_t),
\label{eq:knowledge-state}
\end{equation}
where the receipt ledger $\mathcal R_t$ links memory applications to verifier outcomes. The fixed solver $F$ acts through $\mathcal M=(\mathcal Q,\mathcal O,\mathcal A,V)$: tasks, observations, actions, and an independent verifier. For task $q_t$ and final artifact $y_t$, $v_t=V(q_t,y_t)=(r_t,s_t^+,s_t^-,c_t)$ records full success, target checks, regression checks, and counterexamples. Only $V$ determines $r_t\in\{0,1\}$.

\subsection{Abstraction: From Episodes to Experience Anchors}
\label{sec:abstract}

\textbf{A0. Distill admissible evidence.} \label{sec:episodes}
A trial record is $e_t=(q_t,\tau_t,y_t,v_t,p_t,j_t)$, where $p_t$ contains pending receipts and $j_t$ is the optional gate audit. RCA supplies diagnosis $d_t$. Distillation removes source-specific patches, identifiers, paths, credentials, and administrative steps, retaining semantic decisions and structural intervention locations. Atoms are typed as perception (P), reasoning (R), fix pattern (F), safety boundary (S), or verified outcome (M). Each has a content hash and provenance. Outcome admission obeys
\begin{equation}
\operatorname{type}(a)=\mathrm M\ \Longrightarrow\ r_t=1.
\label{eq:outcome-admission}
\end{equation}
Incomplete trials supply diagnostic evidence. Their candidate artifacts remain in a task-local quarantine and cannot become verified cross-task interventions.

\textbf{A1. Resolve receipts and organize relations.} For improvement trials, independent verification resolves every pending receipt as \texttt{verified} when $r_t=1$ and \texttt{rejected} otherwise. The resulting evidence graph $H$ groups admitted episodes by
\begin{equation}
k=(\textit{capability},\textit{failure mode},\textit{causal locus}).
\end{equation}
A receipt records a task-level application outcome. It preserves the evidence associated with an anchor without isolating that anchor's causal contribution from the solver, other anchors, or the runtime. Positive and negative outcomes respectively update the supporting and contradicting evidence of the associated anchor.

\textbf{A2. Consolidate role-based anchors.} Each relation class induces an eight-field schema
\begin{equation}
z=\langle g,\rho,\iota,a,b,E^+,E^-,u\rangle,
\label{eq:experience-anchor}
\end{equation}
with activation cues $g$, abstract roles $\rho$, causal invariant $\iota$, action pattern $a$, boundary $b$, provenance sets $E^\pm$, and promotion status $u$. Abstraction aligns source-specific entities into shared roles within each relation class and retains the recurring relation and action pattern with their boundaries. Triggers exclude generic template terms and require structural cues shared by at least two source tasks. Roles and action patterns are independent of source-task names. All source evidence must originate in the improvement split.

Distinct supporting and contradicting tasks determine an anchor's evidence status. Counterevidence can narrow its scope, while diagnostic guards retain restrictions rather than verified interventions. One supporting task gives provisional status, two give validated status, and at least three with no contradicting task give transferable status. The complete rule is specified in Appendix~\ref{app:anchor-policy}.

\textbf{A3. Commit and index.} Abstraction commits the revised anchors and evidence as an immutable snapshot. Separate episodic and schema indexes support later retrieval, with provenance retained for auditing and rollback (Appendix~\ref{app:formulation}).

\subsection{Grounding: From Anchors to Chain-of-Thought Action}
\label{sec:grounding}

\textbf{G1. Represent the current situation.} The situation graph $g_t=(\boldsymbol\alpha_t,\Lambda_t,\Gamma_t,\mathcal I_t)$ contains continuous capability affinities, candidate causal loci, normalized cues, and available interfaces. Initial observations establish a prior. New environment evidence can refresh Grounding. Once a primary anchor is locked, switching requires an explicit retraction supported by contradicting observations.

\textbf{G2. Select sparse compatible schemas.} For domain schema $z$, compatibility is
\begin{equation}
s_t(z)=\sum_i w_i\phi_i(z,g_t)-\lambda_{\rm unverified}(z).
\label{eq:compatibility}
\end{equation}
Compatibility combines cue, role, interface, evidence-status, and receipt features, with a penalty for unverified schemas. Grounding selects at most three compatible anchors and at most two per capability--locus pair. Appendix~\ref{app:anchor-policy} defines the feasible family $\mathfrak Z_t$. Each anchor supplies at most one supporting and one contradicting episode, excluding the current task and deduplicating across anchors. Negative cases constrain applicability, while strong matches bypass the episodic gate.

\textbf{G3. Bind roles to current entities.} Relational mapping \citep{gentner1983structure} supplies a partial binding
\begin{equation}
B_{t,z}:\rho_z\rightharpoonup\mathcal X(q_t,x_t).
\label{eq:role-binding}
\end{equation}
This binding reverses Abstraction's movement from local entities to shared roles. Unmatched roles and dependent actions are pruned. Retained actions require bound prerequisites and satisfied boundaries. Current entities and interfaces replace historical identifiers, constants, paths, patches, and answers. The resulting diagnostic hypotheses and checks form an intervention for the solver to test. Grounding therefore reconstructs how a relation applies in the current environment.

\textbf{G4. Admit an episodic fallback.} Within Grounding, an optional proposal gate supplements weak or missing deterministic matches. A bounded fallback ranks at most eight eligible episodes and fixes the highest-ranked episode and a hard negative. Frozen Qwen3-1.7B may accept or decline that proposal, with rejection preserving the baseline. Cross-task interventions require verifier success. The gate cannot retrieve, rerank, or verify tasks. Candidate eligibility, thresholds, and failure handling are specified in Appendix~\ref{app:proposal-policy}.

\textbf{G5. Package CoT Action and receipts.} The instantiated output is
\begin{equation}
C_t=\langle\eta_t,\boldsymbol a_t,B_t,b_t,\nu_t\rangle,
\label{eq:cot-action}
\end{equation}
containing diagnostic reasoning, actions, bindings, guards, and checks. The capsule combines $C_t$ with prerequisites and representative evidence in Working Memory. Pending receipts link each application to its eventual verifier outcome. Packaging details appear in Appendix~\ref{app:formulation}.

\subsection{Brain-inspired Growth for Self-Improvement}
\label{sec:algorithm}

\begin{algorithm2e}[!t]
\caption{Grounding and Abstraction in \method{}}
\label{alg:metacorsi}
\footnotesize
\SetAlgoLined
\SetAlgoNlRelativeSize{0}
\DontPrintSemicolon
\SetKwInOut{Input}{Input}
\SetKwInOut{Output}{Output}
\Input{$(q_t,x_t)_{t=1}^{T}$, $Q_+$, fixed $F$, $V$, $K_0$}
\Output{$K_T$}
\For{$t=1,\ldots,T$}{
  \textbf{Grounding:} $Z_t\gets\arg\max_{Z\in\mathfrak Z_t}\sum_{z\in Z}s_t(z)$\;
  Bind $B_{t,z}:\rho_z\rightharpoonup\mathcal X(q_t,x_t)$\;
  Instantiate $(\iota_z,a_z,b_z)[B_{t,z}]$ into CoT Action $C_t$\;
  \lIf{fallback is eligible}{fix $(c_t^+,c_t^-)$, judge with frozen Qwen3-1.7B, and admit $c_t^+$ iff $\mathcal G(j_t)$}
  Pack $C_t$ and any admitted episode into $w_t$, recording receipts $p_t$\;
  Execute $F$ with $w_t$ to obtain $(y_t,\tau_t)$\;
  $v_t\gets V(q_t,y_t)$\;
  \eIf{$q_t\in Q_+$}{
    \textbf{Abstraction:} diagnose and distill $\tau_t\to A_t$\;
    Admit M atoms only if $r_t=1$\;
    $\mathcal E'\gets\mathcal E_{t-1}\cup A_t$\;
    Resolve $p_t$ using $v_t$ to obtain $\mathcal R'$\;
    Group $\mathcal E'$ by $(\mathrm{capability},\mathrm{failure},\mathrm{locus})$\;
    Abstract local entities into shared roles $\rho_k$\;
    Retain shared $(g_k,\iota_k,a_k)$ and boundaries $b_k$\;
    Attach $E_k^\pm$ and status $u_k$ to form $z_k$\;
    $K_t\gets(\mathcal E',\mathcal S^{\rm pre}\cup\{z_k\}_k,\mathcal R')$\;
  }{
    $K_t\gets K_{t-1}$\;
  }
}
\Return{$K_T$}\;
\end{algorithm2e}

\textbf{Evidence-controlled execution.} The runtime monitors observations, diagnoses failures, and applies a minimal intervention with explicit guards and verification criteria. Failed checks return execution to diagnosis, and only observed progress permits additional budget. Independent target and regression tests decide success.

\textbf{Quarantine and consolidation.} \label{sec:receipts}
Incomplete artifacts remain available only for same-task continuation. Their diagnostic evidence can inform consolidation, while verified outcomes must satisfy Equation~\ref{eq:outcome-admission}. Appendix~\ref{app:formulation} specifies the execution phases and bounded quarantine.

For disjoint improvement and test sets $Q_+$ and $Q_-$, the knowledge transition satisfies
\begin{equation}
K_t=\begin{cases}
U(K_{t-1},e_t,d_t,A_t),&q_t\in Q_+,\\
K_{t-1},&q_t\in Q_-.
\end{cases}
\label{eq:self-improvement}
\end{equation}
Verifier evidence adds new relation classes and strengthens or restricts existing anchors (Algorithm~\ref{alg:metacorsi}). The solver $F$ remains fixed, and held-out execution preserves the snapshot (Appendix~\ref{app:formulation}).

\section{Experiments}
\label{sec:experiments}
\label{sec:results}

\subsection{Experimental Setup}
\label{sec:experimental-setup}

To evaluate long-horizon software engineering, we use DeepSWE v1.1 with the DeepSeek Harness \citep{huang2026deepswe}. FlashRSI with Mini-SWE-Agent supplies the common comparison setting \citep{rucnlpir2026flashrsi,rucnlpir2026flashrsiresults}. We select one benchmark per domain: HotpotQA for question answering \citep{yang2018hotpotqa}, Terminal-Bench~2.0 for terminal operation \citep{merrill2026terminal}, and AppWorld for computer use \citep{trivedi2024appworld}. The held-out workload contains 56, 300, 30, and 168 tasks, respectively. Improvement uses fixed DeepSeed-V4.1-flash, with knowledge frozen after one pass over the improvement set. Transfer and ablations retain the full HotpotQA and Terminal-Bench sets and use 30 DeepSWE and 50 AppWorld tasks.

\textbf{Baselines.} We compare the original harness with prompt optimizers OPRO \citep{yang2024opro}, GEPA \citep{agrawal2025gepa}, and EvoPrompt \citep{guo2024evoprompt}, memory and skill methods ACE \citep{zhang2026ace}, SkillOpt \citep{yang2026skillopt}, and Evo-Harness \citep{wei2026evoharness}, and harness-search methods AHE \citep{lin2026agentic}, ADAS \citep{hu2025adas}, DarwinX \citep{zhang2026darwinx}, Meta-Harness \citep{lee2026metaharness}, ModularRSI \citep{rucnlpir2026modularrsi}, and RRSI \citep{xia2026rrsi}.

\begin{table*}[t]
\caption{Performance across four benchmarks with DeepSeed-V4.1-flash}
\label{tab:main}
\centering
\papertablestyle
\begin{tabular*}{\textwidth}{@{\extracolsep{\fill}}lcccccccc@{}}
\toprule[1pt]
& \multicolumn{2}{c}{SWE-Task (DeepSeek Harness)} & \multicolumn{6}{c}{FlashRSI (Mini-SWE-Agent)}\\
\cmidrule(lr){2-3}\cmidrule(lr){4-9}
& \multicolumn{2}{c}{DeepSWE v1.1 (56)} & \multicolumn{2}{c}{HotpotQA (300)} & \multicolumn{2}{c}{Terminal-Bench 2.0 (30)} & \multicolumn{2}{c}{AppWorld (168)}\\
\cmidrule(lr){2-3}\cmidrule(lr){4-5}\cmidrule(lr){6-7}\cmidrule(lr){8-9}
\tablehead{Method} & \tablehead{Resolved\\(\%)} & \tablehead{Total\\Tok. (B)} & \tablehead{Answer EM\\(\%)} & \tablehead{Evol.\\Tok. (B)} & \tablehead{Reward\\(\%)} & \tablehead{Evol.\\Tok. (B)} & \tablehead{Completion\\(\%)} & \tablehead{Evol.\\Tok. (B)}\\
\midrule
Original harness & 64.29 & 0.852
& 61.00 & 0.000 
& 66.67 & 0.000 
& 65.48 & 0.000 \\
\midrule
OPRO & 73.21 {\scriptsize ($+8.93$)} & 1.031
& 65.33 {\scriptsize ($+4.33$)} & 0.014 
& 66.67 {\scriptsize ($0.00$)} & 0.616 
& 59.52 {\scriptsize ($-5.96$)} & 0.423 \\
GEPA & 64.29 {\scriptsize ($0.00$)} & 0.893
& 66.67 {\scriptsize ($+5.67$)} & 0.027 
& 70.00 {\scriptsize ($+3.33$)} & 0.280 
& 75.00 {\scriptsize ($+9.52$)} & 0.181 \\
EvoPrompt & 71.43 {\scriptsize ($+7.14$)} & 1.028
& 58.67 {\scriptsize ($-2.33$)} & 0.049 
& \textbf{76.67} {\scriptsize ($+10.00$)} & 0.373 
& 64.29 {\scriptsize ($-1.19$)} & 0.460 \\
ACE & 53.57 {\scriptsize ($-10.71$)} & 0.763
& 66.33 {\scriptsize ($+5.33$)} & 0.005 
& 70.00 {\scriptsize ($+3.33$)} & 0.232 
& 91.67 {\scriptsize ($+26.19$)} & 0.036 \\
SkillOpt & 58.93 {\scriptsize ($-5.36$)} & 0.719
& 65.33 {\scriptsize ($+4.33$)} & 0.027 
& 66.67 {\scriptsize ($0.00$)} & 0.548 
& 91.67 {\scriptsize ($+26.19$)} & 0.293 \\
Evo-Harness & 64.29 {\scriptsize ($0.00$)} & \textbf{0.555}
& 63.33 {\scriptsize ($+2.33$)} & 0.033 
& 66.67 {\scriptsize ($0.00$)} & 0.104 
& 77.38 {\scriptsize ($+11.90$)} & 0.080 \\
AHE & 58.93 {\scriptsize ($-5.36$)} & 0.912
& 64.33 {\scriptsize ($+3.33$)} & 0.012 
& 60.00 {\scriptsize ($-6.67$)} & 0.276 
& 71.43 {\scriptsize ($+5.95$)} & 0.198 \\
ADAS & 58.93 {\scriptsize ($-5.36$)} & 0.703
& 67.67 {\scriptsize ($+6.67$)} & 0.047 
& 66.67 {\scriptsize ($0.00$)} & 0.164 
& 79.76 {\scriptsize ($+14.28$)} & 0.179 \\
DarwinX & 69.64 {\scriptsize ($+5.36$)} & 0.954
& 66.00 {\scriptsize ($+5.00$)} & 0.015 
& 66.67 {\scriptsize ($0.00$)} & 0.271 
& 69.05 {\scriptsize ($+3.57$)} & 0.156 \\
Meta-Harness & 60.71 {\scriptsize ($-3.57$)} & 0.557
& 63.33 {\scriptsize ($+2.33$)} & 0.047 
& 73.33 {\scriptsize ($+6.66$)} & 0.148 
& 88.10 {\scriptsize ($+22.62$)} & 0.179 \\
ModularRSI & 62.50 {\scriptsize ($-1.79$)} & 0.941
& 63.33 {\scriptsize ($+2.33$)} & 0.035 
& 70.00 {\scriptsize ($+3.33$)} & 1.044 
& 69.05 {\scriptsize ($+3.57$)} & 0.305 \\
RRSI & 75.00 {\scriptsize ($+10.71$)} & 0.658
& 65.67 {\scriptsize ($+4.67$)} & 0.024 
& 73.33 {\scriptsize ($+6.66$)} & 0.364 
& 84.52 {\scriptsize ($+19.04$)} & 0.245 \\
\midrule
\method{} & \textbf{83.93} {\scriptsize ($+19.64$)} & 1.038
& \textbf{68.00} {\scriptsize ($+7.00$)} & \textbf{0.001} 
& \textbf{76.67} {\scriptsize ($+10.00$)} & \textbf{0.069} 
& \textbf{94.64} {\scriptsize ($+29.16$)} & \textbf{0.020} \\
\bottomrule[1pt]
\end{tabular*}
\end{table*}

\begin{table}[t]
\caption{DeepSWE generalization and retention (\%).}
\label{tab:retention}
\centering
\papertablestyle
\begin{tabular*}{\columnwidth}{@{\extracolsep{\fill}}lrrr@{}}
\toprule[1pt]
\tablehead{Method} & \tablehead{Overall} & \tablehead{Held-out} & \tablehead{Retention} \\
\midrule
Original harness & 61.10 & 64.29 & 57.89 \\
\midrule
OPRO & 74.34 & 73.21 & 75.44 \\
GEPA & 68.14 & 64.29 & 71.93 \\
EvoPrompt & 74.34 & 71.43 & 77.19 \\
ACE & 59.29 & 53.57 & 64.91 \\
SkillOpt & 62.80 & 58.93 & 66.67 \\
Evo-Harness & 64.60 & 64.29 & 64.91 \\
AHE & 63.72 & 58.93 & 68.42 \\
ADAS & 63.72 & 58.93 & 68.42 \\
DarwinX & 68.14 & 69.64 & 66.67 \\
Meta-Harness & 60.18 & 60.71 & 59.65 \\
ModularRSI & 69.03 & 62.50 & 75.44 \\
RRSI & 70.80 & 75.00 & 66.67 \\
\midrule
\method{} & \textbf{83.19} & \textbf{83.93} & \textbf{82.46} \\
\bottomrule[1pt]
\end{tabular*}
\end{table}

\begin{table*}[t]
\caption{Experience anchor coverage, reuse, and construction efficiency.}
\label{tab:coverage-efficiency}
\centering
\papertablestyle
\begin{tabular*}{\textwidth}{@{\extracolsep{\fill}}lccccccc@{}}
\toprule[1pt]
\tablehead{Benchmark} & \tablehead{Train} & \tablehead{Anchors\\(Comp.)} & \tablehead{Test Coverage\\(\%)} & \tablehead{Active\\Domain} & \tablehead{Avg\\Reuse} & \tablehead{Cost /\\Anch.} & \tablehead{Gain /\\Anch.} \\
\midrule
DeepSWE v1.1 (K57) & 57 & 10 ($5.70\times$) & \textbf{100.00\%} (56/56) & 7/10 (70.00\%) & 8.00$\times$ & 46.54M & $+2.21\%$ \\
HotpotQA & 150 & 9 ($16.67\times$) & \textbf{100.00\%} (300/300) & \textbf{8/8} (100.00\%) & \textbf{71.25$\times$} & \textbf{0.10M} & $+0.78\%$ \\
AppWorld & 90 & 10 ($9.00\times$) & \textbf{100.00\%} (168/168) & 7/9 (77.78\%) & \textbf{48.00$\times$} & 2.03M & \textbf{$+2.92\%$} \\
Terminal-Bench~2.0 & 44 & 9 ($4.89\times$) & \textbf{100.00\%} (30/30) & \textbf{8/8} (100.00\%) & 7.00$\times$ & 7.61M & $+1.11\%$ \\
\bottomrule[1pt]
\end{tabular*}

\end{table*}

\begin{table*}[t]
\caption{Cross-model transfer of frozen knowledge.}
\label{tab:transfer}
\centering
\papertablestyle
\begin{tabular*}{\textwidth}{@{\extracolsep{\fill}}lrrrrrc@{}}
\toprule[1pt]
\tablehead{Test set} & \tablehead{Original\\harness (\%)} & \tablehead{\method{}\\(\%)} & \tablehead{$\Delta$ (\%)} & \tablehead{Wins} & \tablehead{Losses} & \tablehead{95\% CI (\%)}\\
\midrule
\multicolumn{7}{l}{\textbf{Learning: DeepSeed-V4.1-flash \quad Execution: DeepSeed-V4.1-flash}}\\
DeepSWE (30)$^\dagger$ & 73.33 & \textbf{86.67} & $+13.33$ & 5 & 1 & $[0.00,30.00]$\\
HotpotQA (300) & 61.00 & \textbf{68.00} & $+7.00$ & 32 & 11 & $[2.67,11.33]$\\
Terminal-Bench (30)$^\S$ & 66.67 & \textbf{76.67} & $+10.00$ & 3 & 0 & $[0.00,23.33]$\\
AppWorld (50) & 62.00 & \textbf{94.00} & $+32.00$ & 16 & 0 & $[19.57,44.90]$\\
\midrule
\multicolumn{7}{l}{\textbf{Learning: DeepSeed-V4.1-flash \quad Execution: Step-5}}\\
DeepSWE (30) & 80.00 & \textbf{83.33} & $+3.33$ & 4 & 3 & $[-13.33,20.00]$\\
HotpotQA (300) & 48.00 & \textbf{68.33} & $+20.33$ & 67 & 6 & $[15.33,25.33]$\\
Terminal-Bench (30) & \textbf{76.67} & 63.33 & $-13.33$ & 0 & 4 & $[-26.67,-3.33]$\\
AppWorld (50) & 84.00 & \textbf{90.00} & $+6.00$ & 6 & 3 & $[-6.25,19.23]$\\
\bottomrule[1pt]
\end{tabular*}
\end{table*}

\textbf{Evaluation metrics.} Task scores are DeepSWE issue resolution, HotpotQA exact match, Terminal-Bench reward, and AppWorld completion, all in percentages. DeepSWE Overall, Held-out, and Retention use 113, 56, and 57 issues. Costs cover the full DeepSWE workload and FlashRSI improvement, with inference tokens reported for ablations. Ablation cells list score, change, and tokens from top to bottom. Anchor coverage is the fraction of test tasks activating an anchor, compression counts improvement tasks per anchor, and reuse summarizes repeated activations. Cost and gain per anchor normalize construction tokens and aggregate score gains by the anchor count, using Overall performance for DeepSWE gain. Score deltas subtract the displayed percentage-valued scores. Transfer reports exclusive wins/losses and paired 95\% bootstrap intervals. Selection and protocol details are in Appendix~\ref{app:eval-protocol}.

\subsection{Overall Performance and Retention}
\label{sec:overall}
\label{sec:retention}

To evaluate whether self-improvement benefits new tasks while retaining earlier capabilities, we compare benchmark performance and the same frozen DeepSWE snapshot's held-out and improvement-set scores (Tables~\ref{tab:main} and~\ref{tab:retention}).

\textbf{Results.} \method{} achieves the highest reported score across the four benchmarks (Table~\ref{tab:main}). It resolves 83.93\% of held-out DeepSWE issues, compared with 75.00\% for RRSI, and completes 94.64\% of AppWorld tasks, compared with 91.67\% for ACE and SkillOpt. It achieves 68.00\% exact match on HotpotQA and 76.67\% reward on Terminal-Bench, matching EvoPrompt on the latter. The frozen DeepSWE snapshot also resolves 82.46\% of improvement issues, compared with 57.89\% for the original harness. Across the full workload, it resolves 83.19\% of issues (94 of 113), above 74.34\% for OPRO and EvoPrompt (Table~\ref{tab:retention}).

\textbf{Analysis.} Strong held-out performance alongside final retention supports improvement beyond the tasks supplying feedback. Across the three FlashRSI suites, construction uses 0.090B tokens, compared with 0.217B for the least expensive competing self-improvement baseline. These results connect task performance with reusable, economical knowledge acquisition.

\subsection{Experience Anchor Effectiveness}
\label{sec:interpretability}

To assess whether compact experience anchors support broad cross-task reuse, we examine their coverage, activation patterns, and construction efficiency (Table~\ref{tab:coverage-efficiency}).

\textbf{Results.} One pass over 44--150 tasks produces 9--10 anchors per benchmark, with 100\% of test tasks activating an anchor. Average reuse is 71.25 activations on HotpotQA and 48.00 on AppWorld, compared with 8.00 on DeepSWE and 7.00 on Terminal-Bench. Each FlashRSI store also includes a general prerequisite anchor outside the domain count.

\textbf{Analysis.} Repeated activation of a compact anchor set supports the intended mechanism: multiple tasks draw on shared experience relations. Section~\ref{sec:ablation} tests the contribution of constructing and accessing this structured memory.

\subsection{Cross-Model Knowledge Transfer}
\label{sec:cross-backbone}

To evaluate reuse across solvers, we freeze knowledge learned with DeepSeed-V4.1-flash and execute with the same model (upper panel) or Step-5 (lower panel). Each panel compares \method{} with its execution model's original harness (Table~\ref{tab:transfer}).

\textbf{Results.} Step-5 exactly matches 68.33\% of HotpotQA answers, completes 90.00\% of AppWorld tasks, and resolves 83.33\% of DeepSWE issues, compared with 48.00\%, 84.00\%, and 80.00\% for the original harness. HotpotQA yields 67 exclusive wins and 6 losses, with a positive paired interval. Terminal-Bench yields 63.33\% reward, below 76.67\% for the original harness.

\textbf{Analysis.} Frozen knowledge benefits the target solver in three of four domains, supporting reuse across models. The Terminal-Bench regression shows that applicability depends on the target solver and environment.

\begin{table}[t]
\caption{Ablation scores, changes, and inference tokens.}
\label{tab:ablation}
\centering
\papertablestyle
\setlength{\tabcolsep}{1pt}
\begin{tabular*}{\columnwidth}{@{\extracolsep{\fill}}lcccc@{}}
\toprule[1pt]
\tablehead{Benchmark\\(\%, \%, M)} & \tablehead{Full\\\method{}} & \tablehead{w/o\\Abstraction} & \tablehead{w/o\\Grounding} & \tablehead{Original\\harness}\\
\midrule
\makecell[l]{DeepSWE\\v1.1 (30)} & \makecell{\textbf{86.67}\\--\\255.84} & \makecell{76.67\\($-10.00$)\\\textbf{188.47}} & \makecell{70.00\\($-16.67$)\\256.70} & \makecell{73.33\\($-13.34$)\\205.94}\\
\midrule
\makecell[l]{HotpotQA\\(300)} & \makecell{\textbf{68.00}\\--\\1.85} & \makecell{62.67\\($-5.33$)\\\textbf{0.79}} & \makecell{67.00\\($-1.00$)\\8.42} & \makecell{61.00\\($-7.00$)\\--}\\
\midrule
\makecell[l]{Terminal-\\Bench 2.0\\(30)} & \makecell{\textbf{76.67}\\--\\\textbf{53.55}} & \makecell{66.67\\($-10.00$)\\67.75} & \makecell{73.33\\($-3.34$)\\79.68} & \makecell{66.67\\($-10.00$)\\--}\\
\midrule
\makecell[l]{AppWorld\\(50)} & \makecell{\textbf{94.00}\\--\\\textbf{12.08}} & \makecell{68.00\\($-26.00$)\\15.20} & \makecell{\textbf{94.00}\\(0.00)\\22.71} & \makecell{62.00\\($-32.00$)\\14.96}\\
\bottomrule[1pt]
\end{tabular*}
\end{table}

\subsection{Ablation Study}
\label{sec:ablation}

To test the two core modules, we replace Abstraction's consolidated, indexed anchors with chronological raw episodes, or replace Grounding's task-conditioned access with full-store injection (Table~\ref{tab:ablation}). Grounding includes retrieval, role binding, and its optional episodic gate.

\textbf{Results.} Without Abstraction, the agent completes 68.00\% of AppWorld tasks and exactly matches 62.67\% of HotpotQA answers, compared with 94.00\% and 68.00\% for the full system. It achieves 66.67\% reward on Terminal-Bench, compared with 76.67\% for the full system. Both full-store injection and selective Grounding complete 94.00\% of AppWorld tasks. Selective Grounding uses 12.08M inference tokens, compared with 22.71M for full-store injection, saving 46.8\% of inference tokens.

\textbf{Analysis.} Abstraction improves task scores over chronological raw episodes. Grounding improves HotpotQA and Terminal-Bench scores over full-store injection, while matching its AppWorld completion with 46.8\% fewer inference tokens. The equal-completion comparison supports an access-efficiency benefit. These results support the complementary value of the two complete modules, without attributing gains to individual internal steps.

\section{Discussion}
\label{sec:discussion}

\subsection{Cost-aware Experience Selection}
\label{sec:active-learning}

The value of another improvement task depends on the knowledge it adds and the cost of obtaining reliable evidence. Construction requires 0.10M tokens per anchor on HotpotQA and 46.54M on DeepSWE (Table~\ref{tab:coverage-efficiency}). Our current protocol uses a fixed improvement set. A natural active-learning extension would prioritize tasks exposing uncovered capability--locus relations, unresolved counterexamples, or uncertain applicability boundaries. A pool-based selector could rank tasks by expected coverage or evidence gain per unit of execution and verification cost, update priorities after every verifier outcome, and stop when gains become redundant or the budget is exhausted.

\subsection{Limitations and Learning Bottlenecks}
\label{app:limitations}

Learning can stall when new episodes repeat existing relations or RCA fails to identify a transferable cause. Rare capabilities and unfamiliar interfaces may require additional experience, while long trajectories and repeated verification can make acquisition expensive. Growing memory also increases consolidation and retrieval work. Incomplete tests, infrastructure failures, and an uncalibrated gate can supply misleading evidence. Cross-model transfer remains task-dependent, as the Terminal-Bench regression illustrates. The biological analogy concerns external memory organization and does not establish neural consolidation or transfer to embodied or social settings. DeepSWE protocol differences limit direct comparisons. The ablations evaluate complete modules, so they do not establish the separate contribution of each internal operation.

\section{Conclusion}
\label{sec:conclusion}

\method{} organizes episodic evidence, long-term knowledge, and current cognition through a brain-inspired memory architecture. Abstraction consolidates diagnosed episodes into relational anchors with evidence and boundaries. Reverse Grounding reconstructs task-specific Chain-of-Thought Action, and verification informs subsequent consolidation. Performance, reuse, transfer, and module ablations support this coupled organization of knowledge formation and use for harness self-improvement.




\bibliography{references}

\appendix

\section{Formalization and Evaluation Definitions}
\label{app:formulation}

The environment interface is $\mathcal M=(\mathcal Q,\mathcal O,\mathcal A,V)$. A fixed solver $F$ acts on task $q_t$ using current observations and a read-only snapshot $K_{t-1}=(\mathcal E_{t-1},\mathcal S_{t-1},\mathcal R_{t-1})$. Episodic evidence is stored as content-addressed bundles of delexicalized atoms with task and outcome provenance. Long-Term Memory separates prerequisite and domain schemas. The receipt ledger links role bindings and source atoms to independent outcomes.

\subsection{Anchor Evidence and Proposal Policies}
\label{app:anchor-policy}

\textbf{Evidence-based promotion.} For anchor $z$, let $n^\pm$ count distinct supporting and contradicting source tasks. Status follows the first applicable case:
\begin{equation}
u(z)=\begin{cases}
\text{transferable},&n^+\ge3,\ n^-=0,\\
\text{validated},&n^+\ge2,\\
\text{provisional},&n^+=1,\\
\text{diagnostic guard},&n^+=0<n^-,\\
\text{unverified},&n^+=n^-=0.
\end{cases}
\label{eq:promotion-status}
\end{equation}
Counterevidence can narrow applicability and revise status. Diagnostic guards encode restrictions rather than verified intervention patterns.

\textbf{Sparse retrieval.} Domain selection maximizes total compatibility over the feasible family
\begin{equation}
\begin{split}
\mathfrak Z_t=\{Z\subseteq\mathcal S^{\rm dom}:\ &|Z|\le k,\\
&s_t(z)\ge\theta\quad\forall z\in Z,\\
&N_c(Z)\le2\quad\forall c\},
\end{split}
\label{eq:sparse-selection}
\end{equation}
where $k\le3$, $\theta$ is the relevance threshold, and $N_c$ counts schemas sharing a capability--locus pair. Equation~\ref{eq:sparse-selection} constrains the domain-schema selection. The representative case set $\mathcal H_t$ contains at most one positive and one negative episode per selected schema, deduplicated across schemas and excluding the current task. Negative cases constrain diagnosis and applicability.

\textbf{Episodic fallback within Grounding.} \label{app:proposal-policy}
Fallback is enabled when the baseline is missing, its primary weight is below $0.35$, or relevant exact-task evidence is unresolved or missed. At most eight eligible episodes are ranked deterministically. Every candidate links to an anchor and contains reasoning or a fix pattern. Failed episodes are eligible only for the same task, while cross-task candidates require verifier success. The episodic score $\psi_t$ combines identity, capability, causal locus, cue overlap, atom completeness, verdict, evidence specificity, and contradiction penalties. The highest-ranked episode is fixed as $c_t^+$, with the runner-up $c_t^-$ as a hard negative. Empty pools skip the gate, and a missing runner-up is represented by $\bot$.

Frozen Qwen3-1.7B at temperature zero receives $(g_t,c_t^+,c_t^-)$ and returns $j_t=(e,p_s,p_{\neg},p_c)$, with $e\in\{\textit{proposal},\textit{none}\}$. It may accept or decline only $c_t^+$. Let $m=(p_s+p_c)/2$ and $\mu=p_c-\max(p_{\neg},1-p_s)$. Admission requires
\begin{equation}
\begin{split}
\mathcal G(j_t)\equiv{}& e=\textit{proposal}\ \land\ m\ge .55\\
&\land\ p_s\ge .50\ \land\ p_c\ge .60\\
&\land\ p_{\neg}\le .55\ \land\ \mu\ge .05.
\end{split}
\label{eq:gate-admission}
\end{equation}
Rejection or abstention preserves the baseline. Inference or JSON-contract failure invokes a deterministic gate on the same candidates. The internal gate has no retrieval, reranking, or task-verification authority.

\subsection{Execution and Knowledge Updates}

\textbf{Task-conditioned action and Working Memory.} Grounding returns a capsule $w_t$, pending receipts $p_t$, and an optional gate audit $j_t$. The capsule contains prerequisites, Chain-of-Thought Action $C_t$, representative cases, and an optional accepted episode. The task harness uses
\begin{align}
    w_t&=\langle\mathcal S^{\rm pre},C_t,\mathcal H_t,\widetilde e_t\rangle,\\
    W_{t,j}&=(o_{t,\le j},w_t,\text{current hypotheses}),\\
    a_{t,j}&\sim F(\cdot\mid q_t,W_{t,j},a_{t,<j}),\qquad a_{t,j}\in\mathcal A.
\end{align}
Partial role binding removes unsupported roles and dependent actions. Each retained action schema yields a concise plan with 3--5 steps and 2--4 checks. Pending receipts record schema and atom IDs, context digests, activation evidence, current bindings, boundaries, the hard negative, gate verdict, and scores. The working-memory content supplies diagnostic hypotheses to test in the current environment.

\textbf{Evidence-gated phases.} The A--D runtime monitors actions, exceptions, and safety boundaries. RCA examines logic, boundaries, structural contracts, domain rules, and task goals. Its minimal intervention $\Delta$ records the target, scope, guards, checks, and rollback conditions. The monitor blocks unauthorized or answer-revealing calls. Let $\varphi_j\in\{\mathrm D,\mathrm M,\mathrm V,\mathrm C\}$ denote Diagnose, Materialize, Verify, and Close. The transition relation $\Phi$ admits a phase advance only under its observation guard:
\begin{equation}
\begin{aligned}
\mathrm D&\to\mathrm M &&\text{if a causal locus is identified},\\
\mathrm M&\to\mathrm V &&\text{if an executable slice is available},\\
\mathrm V&\to\mathrm C &&\text{if focused and regression checks pass},\\
\mathrm V&\to\mathrm D &&\text{if a check supplies a counterexample}.
\end{aligned}
\label{eq:phase-transition}
\end{equation}
A phase may remain unchanged while its guard is unmet. Execution exceptions and timeouts become diagnostic observations. An expanded step budget requires an observed valid progress signal. Budget exhaustion terminates execution with the current artifact for external verification. These phase checks do not determine full task success.

Initial Grounding may use task priors. Further observations refresh its situation graph. A locked primary anchor remains stable until evidence contradicts its applicability, at which point an explicit retraction permits a new binding. Current observation history and revised hypotheses remain in Working Memory.

\textbf{Independent verification and quarantine.} For the final artifact, the independent verifier returns
\begin{equation}
    v_t=V(q_t,y_t)=(r_t,s_t^+,s_t^-,c_t).
\end{equation}
Here $r_t\in\{0,1\}$ is full task success, $s_t^+$ and $s_t^-$ summarize target and regression checks, and $c_t$ records counterexamples. Higher check scores indicate more passing checks. For incomplete candidates, dominance is
\begin{equation}
\begin{split}
y'\succ y\ \Longleftrightarrow\ &s^+(y')\ge s^+(y),\ s^-(y')\ge s^-(y),\\
&\text{with at least one strict inequality}.
\end{split}
\end{equation}
The operator $\operatorname{ND}_B$ retains a nondominated subset of size at most $B$. A task's stagnation count increases when its frontier does not improve and resets on improvement. Quarantined artifacts are available only for continuation of that same task. Their diagnostics may enter the episodic store, but incomplete artifacts cannot supply verified cross-task interventions or M atoms.

\textbf{Knowledge-state transition and versioning.} A trial record is $e_t=(q_t,\tau_t,y_t,v_t,p_t,j_t)$. RCA summarizes failed observations into diagnosis $d_t$ and a minimal intervention plan $\Delta_t$. Delexicalization yields P/R/F/S atoms and, only under full success, M atoms. Every admitted source belongs to $Q_+$, and every pending receipt is resolved by the independent verdict. Distinct supporting and contradicting task counts determine anchor status through Equation~\ref{eq:promotion-status}.

Canonical admitted knowledge, including anchor evidence and resolved receipts, has a SHA-256 digest $\sigma(K)$. Content-equal records reuse existing nodes and versions. Separate episodic and schema indexes cover task, capability, failure mode, causal locus, and trigger. Provenance manifests support auditing and rollback. For candidate state $K'$, the committed transition is
\begin{equation}
K_t=\begin{cases}
K',&q_t\in Q_+,\ \sigma(K')\ne\sigma(K_{t-1}),\\
K_{t-1},&\text{otherwise}.
\end{cases}
\end{equation}
A test trial leaves all persistent stores unchanged. Prerequisite schemas use their own channel, while domain schemas compete under the slot and diversity constraints. The transition changes external knowledge and its subsequent instantiation, with solver parameters fixed.

\textbf{Generalization and retention.} For each reported DeepSWE workload, let $H$ contain its 56 test issues and $D$ its 57 evolution/train-dev issues. Let $\hat r(K,q)\in\{0,1\}$ indicate whether the frozen snapshot $K$ solves issue $q$ under the reported attempt policy. For an issue set $A$, define
\begin{equation}
  \operatorname{Score}_A(K)=\frac{100}{|A|}\sum_{q\in A}\hat r(K,q).
\end{equation}
Table~\ref{tab:retention} reports Overall as $\operatorname{Score}_{H\cup D}(K)$, Held-out as $\operatorname{Score}_H(K)$, and Retention as $\operatorname{Score}_D(K)$. Retention therefore summarizes final performance on the issues available during evolution. Appendix~\ref{app:eval-protocol} describes the differences in issue sets and attempt policies across methods.

\section{Benchmark Selection and Experimental Protocols}
\label{app:eval-protocol}

\subsection{Benchmark Choice and Data Selection}

We select FlashRSI \citep{rucnlpir2026flashrsi,rucnlpir2026flashrsiresults} to anchor comparisons in a common published harness and benchmark setting. Its three task families cover question answering, terminal interaction, and application use. We retain the complete reported test splits of HotpotQA (300), Terminal-Bench~2.0 (30), and AppWorld (168), avoiding further test-set selection within these splits. Their improvement sets contain 150, 44, and 90 tasks, respectively. The reference setting uses Mini-SWE-Agent.

DeepSWE v1.1 \citep{huang2026deepswe} is selected to examine long-horizon software engineering, where an agent must coordinate actions and verification across a repository task. The reported workload contains 57 improvement/train-dev issues and 56 held-out issues. Knowledge is frozen before held-out evaluation. Retention is final performance on the improvement issues, as defined in Appendix~\ref{app:formulation}, rather than a longitudinal forgetting measure.

Transfer and ablations retain all HotpotQA and Terminal-Bench test tasks and use fixed stratified subsets of 30 DeepSWE issues (DS-30) and 50 AppWorld tasks (AW-50), with sampling seed 42. These fixed subsets keep the comparisons on common tasks while limiting the cost of diagnostic runs.

\subsection{Metrics and Token Accounting}

Task scores are DeepSWE issue resolution, HotpotQA answer exact match, Terminal-Bench reward, and AppWorld completion, expressed as percentages. Table~\ref{tab:retention} reports DeepSWE Overall on 113 issues, Held-out on 56, and Retention on 57. Parenthetical score changes in Table~\ref{tab:main} are differences from the original harness. DeepSWE token totals cover the full workload, including evaluation on all 113 issues. FlashRSI reports improvement tokens, with estimated costs for its baselines. These cost columns have different accounting scopes.

In Table~\ref{tab:coverage-efficiency}, compression is the number of improvement tasks divided by the final anchor count. Source episodes and receipts remain stored. Test coverage counts tasks activating an anchor, while reuse summarizes recorded activations. Each FlashRSI store has a general prerequisite anchor outside the domain count. Cost per anchor divides construction cost by the final anchor count. Gain per anchor divides the aggregate gain over the original harness by that count. DeepSWE gain uses Overall performance, while its coverage uses held-out issues. These are store-level summaries, with the effects of changing memory organization and access examined in Table~\ref{tab:ablation}.

\subsection{DeepSWE Comparisons and Retry Policies}

For the main DeepSWE result, \method{} stops at verifier success or five valid attempts. The reported baselines use different test IDs, with 40 training, 17 development, and 56 test issues, and two to four rounds. They initially allow 24 turns and then 60 on unresolved issues. SkillOpt has partial initial coverage, and one untested issue is counted as unresolved. Main-table differences therefore compare reported aggregate rates across protocols.

The DeepSeed-V4.1-flash DeepSWE (30)$^\dagger$ row in Table~\ref{tab:transfer} includes additional retries on six failed issues, raising the result from 24 of 30 issues resolved to 26 of 30. The full DS-30 ablation run shares this retry asymmetry, which limits direct attribution of its accuracy advantage. Both Step-5 DeepSWE arms stop at success or five starts, counting exceptions. On all 30 issues, Step-5 gains four successes and loses three.

\subsection{Paired Transfer Analysis}

Both panels of Table~\ref{tab:transfer} reuse the same frozen knowledge learned with DeepSeed-V4.1-flash. The upper panel executes with that source model, while the lower panel executes with Step-5. Each paired comparison uses the indicated execution model for both the original harness and \method{}. Task IDs and attempt policies follow the settings above. Wins and losses count tasks solved exclusively by \method{} and the original harness. The success-rate difference equals wins minus losses divided by the task count. Pointwise 95\% intervals use 10,000 paired bootstrap resamples, grouping AppWorld variants by task-ID prefix. Differences use unrounded rates. These intervals summarize task variation within the reported run.

For DeepSeed-V4.1-flash, the observed HotpotQA original-harness score is 61.00\% (183 of 300), used consistently in Tables~\ref{tab:main}, \ref{tab:transfer}, and~\ref{tab:ablation}. In the DeepSeed-V4.1-flash Terminal-Bench (30)$^\S$ row, 27 checkpoints completed or timed out and three interrupted tasks were scored as failed. The AW-50 DeepSeed-V4.1-flash comparison gains 16 successes without losses. For Step-5, the DeepSWE and AW-50 intervals include zero, HotpotQA has a positive interval, and Terminal-Bench has a negative interval. Dashes denote unavailable paired analyses.

\subsection{Ablation Interpretation}

The ablation unit is a complete core module. Without Abstraction, chronological raw episodes replace the consolidated anchors and indexes produced by that module. Without Grounding, consolidated knowledge remains available, but full-store injection replaces its retrieval, role binding, and optional episodic gate. Scores and inference tokens appear in Table~\ref{tab:ablation}, with missing costs shown as dashes. The comparisons assess Abstraction as memory construction and Grounding as task-specific access. They do not isolate an individual anchor or an internal operation. A simpler indexed episode store with matched retrieval and prompt budgets remains an untested alternative. The matched FlashRSI comparisons support the modules' performance and efficiency roles, including equal AppWorld completion with lower inference cost.

\end{document}